\documentclass[10pt,twocolumn,letterpaper]{article}

\usepackage[pagenumbers]{cvpr}      

\usepackage{setspace}
\usepackage{amsmath}
\usepackage{amssymb}
\usepackage{xcolor}
\usepackage{multirow}
\usepackage{booktabs}
\usepackage[table]{xcolor}
\usepackage{caption}
\usepackage{subcaption}
\usepackage{tabularx}
\usepackage{bm} 
\usepackage[accsupp]{axessibility}
\usepackage[ruled]{algorithm2e}
\usepackage{setspace}
\usepackage{graphicx}



\definecolor{cvprblue}{rgb}{0.21,0.49,0.74}
\usepackage[pagebackref,breaklinks,colorlinks,allcolors=cvprblue]{hyperref}
\definecolor{codegreen}{rgb}{0,0.6,0}
\definecolor{codegray}{rgb}{0.5,0.5,0.5}
\definecolor{codepurple}{rgb}{0.58,0,0.82}
\definecolor{backcolour}{rgb}{0.95,0.95,0.92}
\definecolor{mydarkred}{rgb}{0.8,0.02,0.02}
\definecolor{mydarkorange}{rgb}{0.40,0.2,0.02}
\definecolor{mypurple}{RGB}{111,0,255}
\definecolor{myred}{rgb}{1.0,0.0,0.0}
\definecolor{mygold}{rgb}{0.75,0.6,0.12}
\definecolor{mydarkgray}{rgb}{0.66, 0.66, 0.66}
\definecolor{lightblue}{rgb}{0.93,0.95,1.0}
\definecolor{mygray}{gray}{0.9}
\definecolor{history}{RGB}{255,110,1}
\definecolor{start}{RGB}{255,129,166}
\definecolor{lightpurple}{RGB}{232, 225, 245}
\definecolor{coldblue}{RGB}{219, 229, 245}
\definecolor{pinkrow}{RGB}{248, 232, 236}

\def\confName{CVPR}
\def\confYear{2027}

\title{Semantic Compass: Directional Self-Check Test-Time Scaling for\\Prompt-Faithful Image Generation}

\author{
Yu Zhang$^1$\quad 
Jialei Zhou$^2$~$^\dagger$\quad 
Jiankai Zuo$^3$\quad 
Tianyu Wang$^4$\quad 
Yu Zhang$^5$ \\
Zhiqiang Kou$^6$\quad 
Qi Zhang$^3$\quad 
Lei Zhu$^3$\quad 
Changwei Wang$^3$
\vspace{0.2cm}\\
$^1$Nanyang Technological University \quad 
$^2$ Peking University \quad 
$^3$Tongji University \\ \quad 
$^4$Independent Researcher \quad 
$^5$Macquarie University
\quad 
$^6$The Hong Kong Polytechnic University}
\begin{document}
\twocolumn[{

\maketitle
\begin{center}
\vspace{-0cm}
    \captionsetup{type=figure}
    \includegraphics[width=\linewidth]{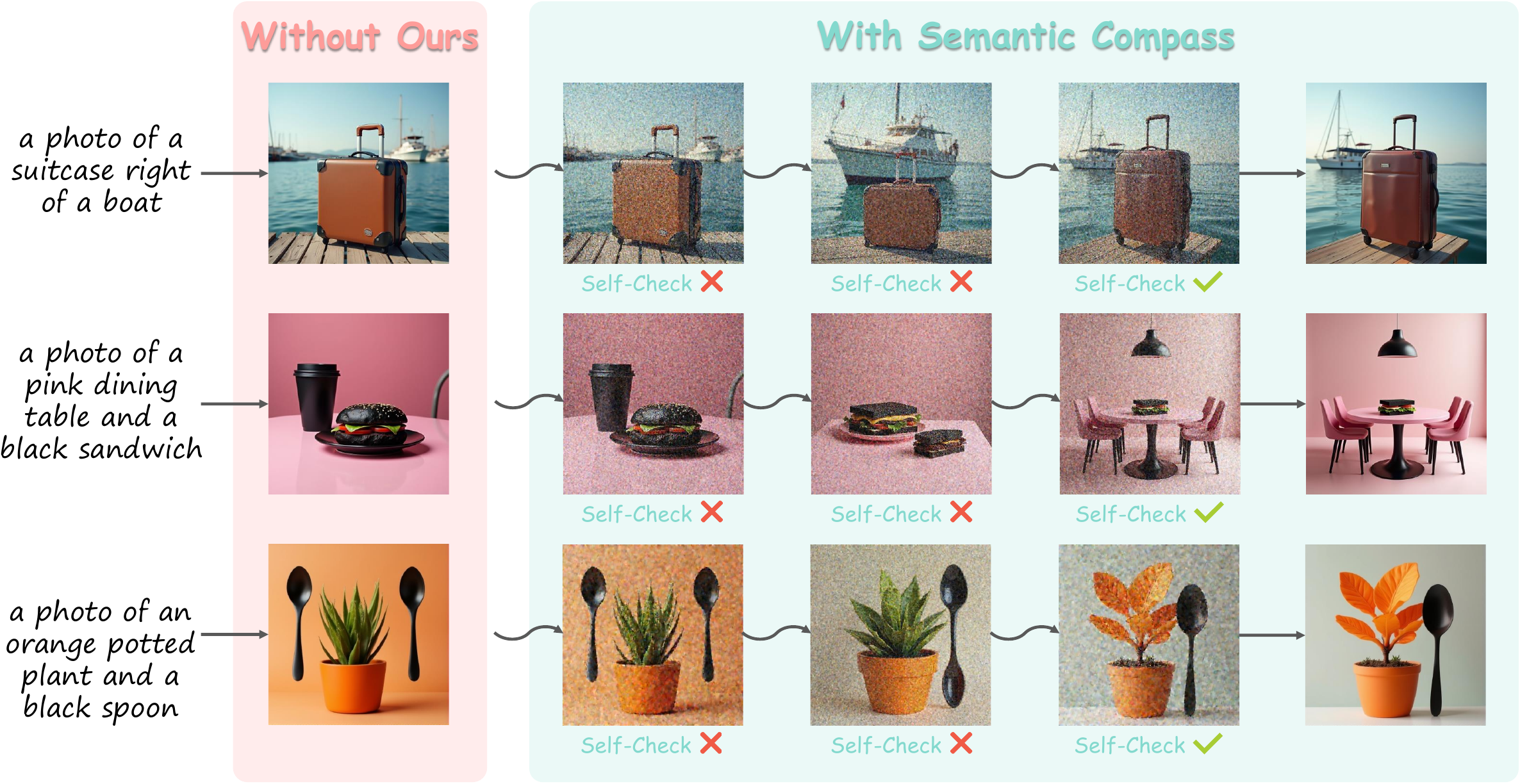}

    \captionof{figure}{Visual comparison of text-to-image generation on LLaDA-o with and without Semantic Compass. Compared to the direct random generation, Semantic Compass performs self-checks on initial generated images and conducts regeneration attempts, making the image semantic attributes more faithful to the original prompts such as object, count, color and position.}
    \label{teaser}
\end{center}
}]

{\let\thefootnote\relax\footnotetext{$^\dagger$Project Lead}}

\begin{abstract}
Unified multimodal diffusion models (UMDMs) have been advancing rapidly, yet their image generation still struggles to maintain semantic faithfulness to the prompt. Since the understanding branch of a UMDM can analyze semantics and verify results, test-time scaling (TTS) offers a training-free remedy. However, existing TTS methods return the verification feedback either as a score, which can only rank candidates, or as a rewritten prompt, which risks semantic drift and lacks strength control. We therefore ask: for TTS on UMDMs, is there a better form in which to return this feedback? We propose Semantic Compass, a self-check TTS framework for UMDMs that returns the feedback as a direction in the conditioning space. Semantic Compass leverages the understanding branch to check the semantic attribute consistency between the decoded intermediate image and the original prompt. It then constructs a contrastive prompt from the inconsistent attributes, which describes what the image actually shows, and takes the difference between the original and the contrastive prompt in the conditioning space to obtain a semantic attribute residual. This residual is scaled and injected into the early timesteps of the next generation attempt, providing a targeted correction of adjustable strength while leaving the original prompt intact. Extensive experiments and analysis validate the effectiveness and efficiency of Semantic Compass. 
\end{abstract}

\section{Introduction}
Multimodal research~\cite{ramesh2021zero,zhang2024mlip,yu2022scaling,gao2026mixture,zhang2026adaptive,ding2021cogview,zhang2026markovian} has advanced steadily in recent years. 
As understanding and generation become increasingly intertwined, 
multimodal models are rapidly evolving from isolated task modeling toward unified modeling of understanding and generation~\cite{wang2022ofa,lu2022unified,team2024chameleon}. This brings a new opportunity for generation: the model is no longer only a generator, but can also analyze semantics and verify its own outputs.

Among unified models, unified multimodal diffusion models (UMDMs)~\cite{yang2025mmada,shi2025muddit,xin2025lumina,li2025lavida-O,you2026llada}, which carry out both understanding and generation by diffusion, hold promise, as they inherit the advantages of the diffusion paradigm, including parallel generation~\cite{nie2026large,chang2022maskgit,swerdlow2025unified} and convenient correction~\cite{wang2025remasking,huang2025don,mounier2025review}. Yet UMDMs struggle to maintain semantic faithfulness to the prompt, frequently producing wrong object counts, incorrect spatial positions, and wrong attribute bindings~\cite{zhao2025unified}. Prior solutions generally rely on architectural modifications, extensive training, or post-editing to mitigate this issue, which may compromise generality, increase training costs, and hinder practical application.

Recently, test-time scaling (TTS)~\cite{snell2024scaling,jaech2024openai,guo2025deepseek,zhang2025survey} has garnered considerable attention as an inference-stage enhancement strategy that requires neither updating model parameters nor modifying model architecture. Its key idea is to allocate additional computation during inference to further unlock the model's latent capabilities. Meanwhile, unified models are widely observed to understand better than they generate~\cite{han2025turning,tang2026endogenous}, making the understanding branch a readily available verifier for the generation branch. dMLLM-TTS~\cite{xin2025dmllm} has shown that the understanding branch of a UMDM can check the results of the generation branch, and its verification score guides TTS towards more prompt-faithful image generation. However, it explores only one form of feedback: a score that selects among candidates rather than correcting them. Which form of feedback better helps correct generation remains unexplored for UMDMs. 

Existing TTS methods return the feedback mainly in two forms. \textit{As a score.} Best-of-$N$ search~\cite{ma2025inference,karthik2023if} and dMLLM-TTS~\cite{xin2025dmllm} are score-based selection methods that follow the parallel scaling~\cite{wang2022self,yao2023tree,brown2024large,ma2025inference} route: they generate multiple candidate trajectories and select among them according to a verification score. However, their improvement comes from exploring many trajectories, which usually incurs considerable computational cost. More importantly, the score only indicates which candidate is better, not what is wrong, and thus provides no direction for correction. \textit{As text.} Prompt rewriting strategies~\cite{khan2025test,wu2025visualprompter,jeong2025culture} are text-based revision methods that follow the sequential scaling~\cite{madaan2023self,shinn2023reflexion,muennighoff2025s1} route, allowing iterative refinement based on previous attempts, typically at a lower additional computational cost. They describe the wrong content and rewrite the prompt for the next attempt. However, the rewritten prompt fails to adjust the conditioning directly, resulting in the following three limitations. \textit{(i)} Semantic drift: prompt rewriting may introduce additional semantics, risking deviation from the original prompt; \textit{(ii)} Indirect control: the rewritten prompt replaces the original conditioning as a whole and cannot directly steer the denoising dynamics, so neither the direction nor the strength of the correction can be controlled, leading to suboptimal correction; \textit{(iii)} Weak emphasis: the rewritten components typically occupy a small proportion of the prompt, yielding unclear corrective signals that lack emphasis and target, and thus can be easily overlooked by the model. The above analysis suggests that a better TTS method for UMDMs should return the feedback neither as a score nor as text, but as a targeted corrective signal that directly adjusts the conditioning of the next generation attempt, with controllable direction and strength.

In light of the above discussion, we propose Semantic Compass, a training-free self-check TTS framework for UMDMs. Unlike score-based selection and text-based revision, Semantic Compass performs direction-based correction: it returns the feedback as a direction in the conditioning space. Semantic Compass first leverages the understanding branch to parse the original prompt into structured semantic attributes (objects, counts, colors, and positions). In each generation attempt, at a checkpoint timestep where the denoising state already contains sufficiently stable semantic content for reliable self-check, the understanding branch extracts the same set of attributes from the decoded intermediate image and checks their consistency with those of the original prompt. If all attributes are consistent, the current generation attempt simply continues to produce the final output. Otherwise, the inconsistent attributes are used to construct a contrastive prompt that describes what the image actually shows. Inspired by activation steering{~\cite{subramani2022extracting,turner2023steering,li2023inference,panickssery2023steering}}, Semantic Compass takes the difference between the original prompt and the contrastive prompt in the conditioning space to obtain a semantic attribute residual, which is scaled and injected into the conditioning of the early denoising timesteps of the next attempt. The residual thus provides a targeted correction that acts directly on the conditioning, with controllable direction and strength, while leaving the original prompt intact. This process repeats until full semantic consistency is achieved or the maximum number of attempts is reached.

Extensive experiments on three representative UMDMs, LLaDA-o~\cite{you2026llada}, MMaDA~\cite{yang2025mmada}, and Muddit~\cite{shi2025muddit}, which cover both continuous and discrete masked diffusion, validate the effectiveness of Semantic Compass. It consistently improves prompt faithfulness on GenEval~\cite{ghosh2023geneval} and DPGBench~\cite{hu2024ella}, with the largest gains on spatial positions and attribute bindings, precisely the errors that UMDMs commonly make; for example, it improves the Position and Color Attribution scores of MMaDA by 100\% and 52\%, respectively. With Semantic Compass, LLaDA-o improves from 0.82 to 0.89 on GenEval, surpassing the compared AR-based unified models. Under comparable computational budgets, Semantic Compass outperforms both score-based selection and text-based revision, and it matches or exceeds Best-of-32 with roughly one fifth of the inference time. These results answer the question raised above: for UMDMs, feedback returned as a direction in the conditioning space corrects generation more effectively and efficiently than feedback returned as a score or as text.

\section{Related Work}

\subsection{Unified Multimodal Diffusion Models}

Unified multimodal models aim to integrate understanding and generation within a single architecture. Early AR-based efforts~\cite{ team2024chameleon,wang2024emu3,chen2025janus,wu2025vila} unify visual and textual tokens via discrete tokenization, yet sequential AR generation constrains fine-grained visual modeling and generation quality. Diffusion models~\cite{chen2023pixart,xie2025sana,shen2025efficient,zhang2026swordsman}, with iterative denoising and controllability, alleviate the limitation of sequential generation and demonstrate strong potential as the backbone of unified architectures. Building on this, LLaDA-o~\cite{you2026llada} adopts a hybrid diffusion strategy that combines masked diffusion for text with continuous diffusion for images, while MMaDA~\cite{yang2025mmada}, Muddit~\cite{shi2025muddit}, Lumina-DiMOO~\cite{xin2025lumina}, and LaViDa-O~\cite{li2025lavida-O} employ fully discrete masked diffusion to unify both modalities. These models possess understanding and generation capabilities, which motivates Semantic Compass.

\subsection{Understanding as Feedback for Generation}

Leveraging understanding to enhance generation is a promising direction, following two paradigms: training-based supervision and inference-time refinement. The former exploit understanding signals via self-supervised alignment~\cite{xie2025reconstruction}, self-improving data construction~\cite{han2025turning,han2026unicorn}, or pre-training data curation~\cite{sun2026rethinking}, or train the model to reflect on and revise its own outputs~\cite{li2025reflect,zhuo2025reflection,tang2026endogenous,wan2026srpo,li2025lavida-O}. The latter correct generation with feedback without updating parameters, including VQA-based evaluation~\cite{singh2023divide}, LLM-controlled self-correction~\cite{wu2024self}, iterative image editing~\cite{lyu2025understanding}, reflection-guided latent optimization~\cite{jiang2026free} and render-and-critique refinement that traces visual defects back to editable figure programs~\cite{liu2026figures}. These methods either require additional training, or target text-to-image diffusion models or AR and AR+diffusion unified models and rely on an external verifier, an editing capability, or gradients. Semantic Compass operates natively within UMDMs and returns the feedback as a direction in the conditioning space, without training, external verifiers, or gradients.

\subsection{Test-Time Scaling}
Test-time scaling (TTS) improves generation quality by allocating additional inference compute without training. Existing TTS methods fall into two routes: parallel and sequential scaling. Parallel ones generate multiple candidates and select the best via scoring models~\cite{hessel2021clipscore,xu2023imagereward} or search strategies~\cite{wang2022self,brown2024large,ma2025inference}, with representative works including TTS-VAR~\cite{chen2025tts}, UniGen~\cite{tian2026unigen}, and dMLLM-TTS~\cite{xin2025dmllm}. In these methods, the feedback is a score: it ranks candidates but does not indicate what to correct, so improvement relies on exploring many trajectories. Sequential scaling~\cite{madaan2023self,shinn2023reflexion,muennighoff2025s1} instead performs iterative refinement, typically returning the feedback as text~\cite{jiang2026raise}, and offering greater computational efficiency~\cite{chen2026unit}. Semantic Compass follows the sequential route but returns the feedback as a direction in conditioning space rather than as a score or text.

\begin{figure*}[t]
\includegraphics[width=1\linewidth]{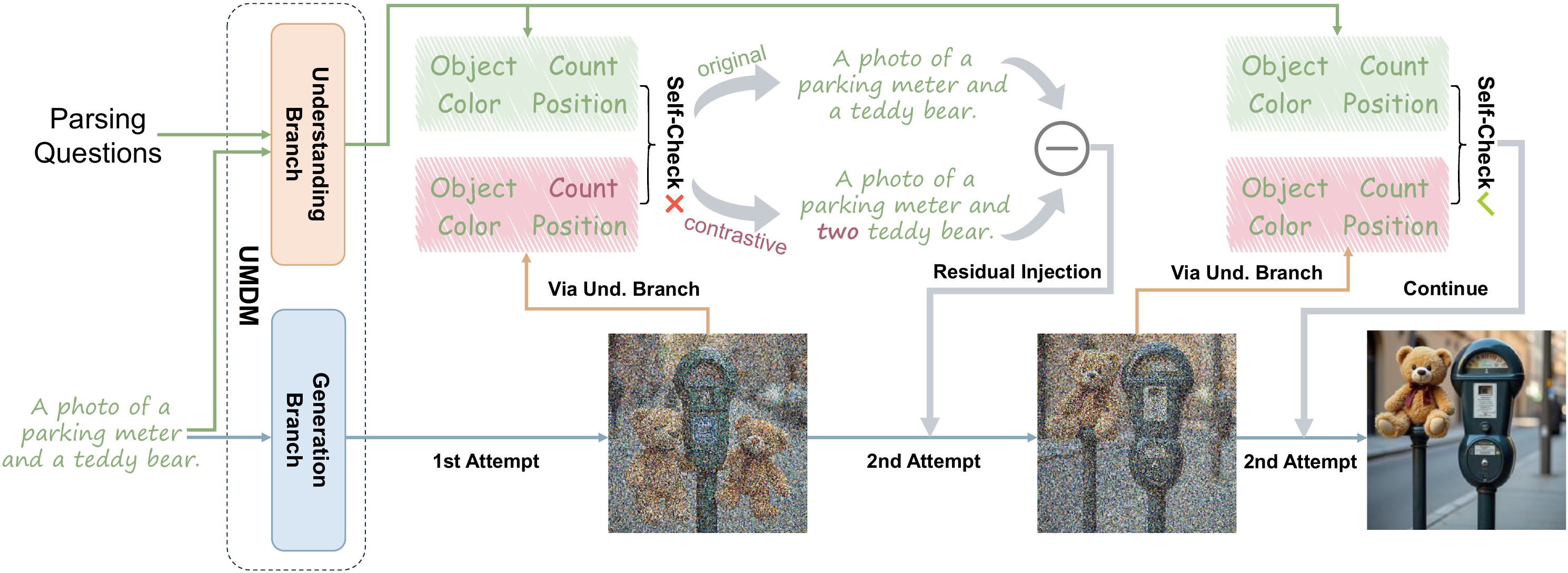}
\vspace{-0.5cm}
\caption{The overall framework of Semantic Compass.}\label{framework}
\vspace{-0.2cm}
\end{figure*}

\section{Methodology}
The overall framework of Semantic Compass is illustrated in Figure \ref{framework}, which incorporates four key components: (1) Prompt Attribute Parsing, (2) Image Attribute Extraction, (3) Attribute Consistency Self-Check and (4) Attribute-Residual-Steered Correction. 

(1) Prompt Attribute Parsing: Semantic Compass feeds a set of designed parsing questions together with the original prompt into the UMDM's understanding branch to parse and extract key semantic attributes from the original prompt, including objects, counts, colors, and positions. 

(2) Image Attribute Extraction: During each generation attempt, Semantic Compass determines a denoising checkpoint timestep by employing an automatic knee-point detection method based on the signal-to-noise ratio curve. At this checkpoint, the denoising state already contains sufficiently stable semantic content. Semantic Compass decodes the denoising state at this checkpoint into an intermediate image (\ie, the initial generated image) and feeds it into the understanding branch to extract its semantic attributes using the same set of parsing questions. 

(3) Attribute Consistency Self-Check: Check the semantic attribute consistency between the original prompt and the decoded intermediate image. If all semantic attributes are fully consistent, continue the current generation attempt and output the generated image as the final result; otherwise, initiate attribute-residual-steered correction to correct the image semantics. 

(4) Attribute-Residual-Steered Correction: Semantic Compass constructs a contrastive prompt by replacing or repeating the inconsistent attributes in the original prompt, and takes the difference between the original prompt and the contrastive prompt in the conditioning space to obtain a semantic attribute residual. This residual is scaled and injected into the conditioning of the early denoising timesteps of the next generation attempt, steering image generation toward semantic faithfulness to the prompt. This process repeats until full semantic consistency is achieved or the maximum number of attempts is reached.

\subsection{Prompt Attribute Parsing}

\(\mathcal{Q}=\{q_{\mathrm{obj}}, q_{\mathrm{cnt}}, q_{\mathrm{col}}, q_{\mathrm{pos}}\}\) is a set of parsing questions we designed, which respectively contain questions for querying object, count, color, and position attributes.

For a given original prompt \(P\), we first leverage the understanding branch \(Branch_{\mathrm{und}}\) of the UMDM to query the object attribute of prompt \(P\) through the object parsing questions \(q_{\mathrm{obj}}\):
\begin{equation}
    X_{P}^{\mathrm{obj}} = Branch_{\mathrm{und}}(q_{\mathrm{obj}}, P).
\end{equation}

Through a structured processing \(\Phi(\cdot)\), we can obtain the object attribute ordered set \(\mathcal{A}_{P}^{\mathrm{obj}} = \Phi(X_{P}^{\mathrm{obj}})\). Then, according to the object order in ordered set 
\(\mathcal{A}_{P}^{\mathrm{obj}}\), we sequentially query the count, color, and position attributes of all objects, denoted as 
\(X_{P}^{\mathrm{cnt}}\), \(X_{P}^{\mathrm{col}}\), and \(X_{P}^{\mathrm{pos}}\), respectively. 
Similarly, through a structured processing, we obtain the structured count, color, and position attribute ordered sets: \(\mathcal{A}_{P}^{\mathrm{cnt}}, \mathcal{A}_{P}^{\mathrm{col}}, \mathcal{A}_{P}^{\mathrm{pos}}.\) Therefore, we can obtain the semantic attribute ordered set of the original prompt \(P\), denoted as \(\mathcal{A}_{P}\):
\begin{equation}
    \mathcal{A}_{P}
=
(
\mathcal{A}_{P}^{\mathrm{obj}},
\mathcal{A}_{P}^{\mathrm{cnt}},
\mathcal{A}_{P}^{\mathrm{col}},
\mathcal{A}_{P}^{\mathrm{pos}}
).
\end{equation}

\subsection{Image Attribute Extraction}
The core objective of this component is to extract semantic attributes, including object, count, color, and position, from the decoded intermediate image, whose semantic content is already sufficiently stable. Therefore, the selection of the checkpoint timestep at which this image is decoded is particularly important. If selected too early, the image remains heavily corrupted by noise and semantic information has yet to emerge, making it difficult for the understanding branch to extract accurate semantics; if selected too late, the image semantics have already been stable for several steps, thereby losing the value of early prediction and incurring unnecessary decoding and understanding cost.

To address this, we adopt an automatic knee-point detection method based on the signal-to-noise ratio (SNR) curve to determine the checkpoint timestep. SNR measures the relative dominance of the signal component over the noise component throughout the denoising process: it is extremely low at the beginning of denoising and rises continuously as denoising progresses. The knee point of the SNR curve, \ie, its point of maximum curvature, marks the transition where the growth rate of SNR changes most sharply. Before the knee point, semantic structure has not yet sufficiently emerged and the understanding branch can hardly achieve accurate extraction; after the knee point, semantic information has largely stabilized and the extraction results are highly consistent with those from the final image. The knee point is thus a timestep where the semantic content is already sufficiently stable while generation has not yet finished, making it a suitable position for the checkpoint.

For all samples in a batch, we compute the average SNR $\overline{snr}_{t}$ at each timestep $t=0,1,\cdots,S-1$. Since curvature depends on the scale of the two axes, we normalize both to $[0,1]$ and obtain a discrete curve $\{(x_t,y_t)\}$ with $x_t=t/(S-1)$ and $y_t=g(\overline{snr}_{t})$, where $g(\cdot)$ denotes min-max normalization. We then apply the discrete maximum curvature method to identify the knee point of this curve. Specifically, with step size $h=1/(S-1)$, we compute the first-order and second-order finite differences:
\begin{equation}
\Delta y_t = \frac{y_{t+1} - y_{t-1}}{2h}, \quad 
\Delta^2 y_t = \frac{y_{t+1} - 2y_t + y_{t-1}}{h^2}.
\end{equation}
The discrete curvature is then computed as:
\begin{equation}
\kappa_t = \frac{|\Delta^2 y_t|}{\left(1 + (\Delta y_t)^2\right)^{3/2}},
\end{equation}
which measures the bending degree of the SNR curve. Its maximum corresponds to the timestep where the SNR growth changes most significantly. Thus, we select the checkpoint timestep $t^\# = \arg\max_t \kappa_t$. 

After that, the denoising state at timestep \(t^\#\) is decoded by the image decoder of the UMDM to obtain the intermediate image \(I\). 

For the intermediate image \(I\), similar to prompt attribute parsing, we adopt the same set of parsing questions 
\(\mathcal{Q}=\{q_{\mathrm{obj}}, q_{\mathrm{cnt}}, q_{\mathrm{col}}, q_{\mathrm{pos}}\}\) 
and the understanding branch \(Branch_{\mathrm{und}}\) to query the key semantic attributes of the image, denoted as \(X_I\):
\begin{equation}
        Branch_{\mathrm{und}}(\mathcal{Q}, I)= X_{I} =(
X_{I}^{\mathrm{obj}},
X_{I}^{\mathrm{cnt}},
X_{I}^{\mathrm{col}},
X_{I}^{\mathrm{pos}}
).
\end{equation}

Following the order of the parsed objects, we apply a structured processing \(\Phi(\cdot)\) to obtain the ordered set of semantic attributes of the intermediate image, denoted as \(\mathcal{A}_{I}\):
\begin{equation}
    \Phi(X_{I})=\mathcal{A}_{I}
=
(
\mathcal{A}_{I}^{\mathrm{obj}},
\mathcal{A}_{I}^{\mathrm{cnt}},
\mathcal{A}_{I}^{\mathrm{col}},
\mathcal{A}_{I}^{\mathrm{pos}}
).
\end{equation}

\subsection{Attribute Consistency Self-Check}
After obtaining the semantic attribute ordered sets \(\mathcal{A}_{P}\) and \(\mathcal{A}_{I}\) of the original prompt and the intermediate image, Semantic Compass performs the semantic attribute consistency self-check to determine whether the current generation attempt should be continued or corrected. Unlike holistic image-text matching, our consistency self-check performs strict one-to-one attribute comparisons, enabling Semantic Compass not only to identify the inconsistency between the image and the prompt, but also to find out the specific semantic attributes that lead to the inconsistency.

Since the semantic attribute sets are both ordered, we can directly perform one-to-one comparisons. For the $i$-th elements of the two ordered sets, $\mathcal{A}_{P}[i]$ and $\mathcal{A}_{I}[i]$, their consistency can be defined as:
\begin{equation}
    \delta_i = \mathbb{I}\left(\mathcal{A}_{P}[i] = \mathcal{A}_{I}[i]\right),
\end{equation}
where $\mathbb{I}(\cdot)$ denotes the indicator function. If the two elements at the $i$-th position are consistent, $\delta_i = 1$, otherwise $\delta_i = 0$. Furthermore, the semantic attribute consistency between the original prompt and the intermediate image can be calculated as: 
\begin{equation}
    \Delta(\mathcal{A}_{P}, \mathcal{A}_{I})
    =
    \prod_{i=1}^{|\mathcal{A}_{P}|}
    \delta_i.
\end{equation}

If $\Delta(\mathcal{A}_{P}, \mathcal{A}_{I})=1$, the semantic attributes of the original prompt and the intermediate image are fully consistent, and the current generation attempt continues; otherwise, there are inconsistent semantic attributes and the image semantics need to be corrected.

\subsection{Attribute-Residual-Steered Correction}

As discussed earlier, a verification score cannot correct the image, and prompt rewriting suffers from three limitations: semantic drift, indirect control, and weak emphasis. We argue that the root cause of these limitations is that the feedback is returned as text: the rewritten prompt replaces the conditioning as a whole rather than adjusting it directly. As a result, the model still cannot clearly know how the semantics of the intermediate image deviate from the original prompt, nor in which direction and with what strength the correction should be made. Thus, a different form of feedback is required, one that acts directly on the conditioning.

Motivated by activation steering~\cite{subramani2022extracting,turner2023steering,li2023inference,panickssery2023steering}, we return the feedback as a residual in the conditioning space, since a residual is naturally suitable for guiding the correction direction. First, a residual represents the difference between two states, and this difference is exactly where the semantic deviation occurs and needs to be corrected. Second, when computing the residual, the semantic attributes that are already consistent cancel out, allowing the model to focus on the inconsistent ones. Third, the residual is added to the conditioning representation of the original prompt, which enables direct adjustment with a controllable strength while leaving the original prompt intact.

To obtain the residual, we construct a contrastive prompt from the inconsistent attributes. We first collect the indices of the inconsistent attributes found by the self-check, $\mathcal{M}=\left\{i \mid \mathcal{A}_{P}[i] \neq \mathcal{A}_{I}[i]\right\}$, and then build the set of target attributes $\mathcal{A}_{P}^{+}$ that the prompt asks for and the set of observed attributes $\mathcal{A}_{I}^{-}$ that the intermediate image actually shows:
\begin{equation}
    \mathcal{A}_{P}^{+}
    =
    \left\{
    \mathcal{A}_{P}[i] \mid i \in \mathcal{M}
    \right\}, \quad \quad \mathcal{A}_{I}^{-}
    =
    \left\{
    \mathcal{A}_{I}[i] \mid i \in \mathcal{M}
    \right\}.
\end{equation}

We consider two types of contrastive prompts. The replacement prompt $P_{\mathrm{replace}}$ is constructed by replacing the inconsistent attributes in the original prompt $P$ with the observed attributes from $\mathcal{A}_{I}^{-}$. The repetition prompt $P_{\mathrm{repeat}}$ is constructed by repeating the target attributes from $\mathcal{A}_{P}^{+}$ at their positions in $P$. The two corresponding semantic attribute residuals, $\mathbf{r}_{replace}$ and $\mathbf{r}_{repeat}$ are:
\begin{align}
    \mathbf{r}_{\mathrm{replace}}
    &=
    E(P) - E(P_{\mathrm{replace}}), \\
    \mathbf{r}_{\mathrm{repeat}}
    &=
    E(P_{\mathrm{repeat}}) - E(P).
\end{align}
where \(E(\cdot)\) denotes the conditioning representation of a prompt in the generation branch. Both residuals are directions in the conditioning space: $\mathbf{r}_{\mathrm{replace}}$ points from what the image shows toward what the prompt asks for, and $\mathbf{r}_{\mathrm{repeat}}$ further strengthens the requested attributes.

\begin{table*}[t]
\centering
\small
\setlength{\tabcolsep}{8.4pt}
\caption{Comparison of AR-based and diffusion-based models with Semantic Compass on GenEval. Best of $N$ selects the Top-1 result from $N=3$ independent generations, while Rewrite iteratively refines prompts based on previous generated images in up to three attempts. dMLLM-TTS initializes $T=32$ trajectories, and progressively prunes them to $K=8$ trajectories for completion and final selection. To avoid interference from its own prompt rewriting in our analysis, LLaDA-o$^{\diamondsuit}$ is evaluated without prompt rewriting. Since only the non-RL weights of MMaDA$^{\heartsuit}$ are publicly available, we evaluate this version instead of the RL-enhanced one reported in the original paper.}
\vspace{-0.2cm}
\label{tab:geneval_unified}
\begin{tabular}{lccccccc}
\toprule
\textbf{Method} & \textbf{Single Obj.} & \textbf{Two Obj.} & \textbf{Counting} & \textbf{Colors} & \textbf{Position} & \textbf{Color Attr.} & \textbf{Overall} \\
\midrule[0.5pt]
\rowcolor{lightpurple}
\multicolumn{8}{c}{\textbf{\textit{AR-based Models}}} \\
\midrule[0.5pt]
SEED-X~\cite{ge2024seed}      & 0.97 & 0.58 & 0.26 & 0.80 & 0.19 & 0.14 & 0.49 \\
Show-o~\cite{xie2024show}      & 0.95 & 0.52 & 0.49 & 0.82 & 0.11 & 0.28 & 0.53 \\
Janus-Pro~\cite{chen2025janus}   & 0.99 & 0.89 & 0.59 & 0.90 & 0.79 & 0.66 & 0.80 \\
BAGEL~\cite{deng2025emerging}       & 0.99 & 0.94 & 0.81 & 0.88 & 0.64 & 0.63 & 0.82 \\
\midrule[0.5pt]
\rowcolor{pinkrow}
\multicolumn{8}{c}{\textbf{\textit{Diffusion-based Models}}} \\

\midrule[0.5pt]
LLaDA-o$^{\diamondsuit}$    & 0.98 & 0.96 & 0.77 & 0.86 & 0.62 & 0.71 & 0.82 \\
\quad + Best of $N$  & 0.99 & 0.96 & 0.80 & 0.88 & 0.64 & 0.73 & 0.83  \\
\quad + Rewrite    & 0.99 & 0.97 & 0.82 & 0.87 & 0.67 & 0.79 & 0.85 \\
\quad + \textbf{Semantic Compass}      & 0.99\rlap{$^{\textcolor{red}{\scriptsize +1.02\%}}$} & 0.98\rlap{$^{\textcolor{red}{\scriptsize +2.08\%}}$} & 0.84\rlap{$^{\textcolor{red}{\scriptsize +9.09\%}}$} & 0.96\rlap{$^{\textcolor{red}{\scriptsize +11.63\%}}$} & 0.71\rlap{$^{\textcolor{red}{\scriptsize +14.52\%}}$} & 0.85\rlap{$^{\textcolor{red}{\scriptsize +19.72\%}}$} & 0.89\rlap{$^{\textcolor{red}{\scriptsize +8.54\%}}$} \\

\midrule[0.5pt]
MMaDA$^{\heartsuit}$      & 0.96 & 0.60 & 0.45 & 0.81 & 0.14 & 0.25 & 0.54 \\
\quad + Best of $N$    & 0.97 & 0.69 & 0.45 & 0.83 & 0.25 & 0.29 & 0.58 \\
\quad + Rewrite    & 0.97 & 0.75 & 0.49 & 0.84 & 0.28 & 0.32 & 0.61 \\
\quad + dMLLM-TTS &0.99 & 0.81 & 0.52 & 0.92 & 0.33 & 0.37 & 0.66  \\
\quad + \textbf{Semantic Compass}       & 0.99\rlap{$^{\textcolor{red}{\scriptsize +3.13\%}}$} & 0.79\rlap{$^{\textcolor{red}{\scriptsize +31.67\%}}$} & 0.52\rlap{$^{\textcolor{red}{\scriptsize +15.56\%}}$} & 0.90\rlap{$^{\textcolor{red}{\scriptsize +11.11\%}}$} & 0.28\rlap{$^{\textcolor{red}{\scriptsize +100.00\%}}$} & 0.38\rlap{$^{\textcolor{red}{\scriptsize +52.00\%}}$} & 0.64\rlap{$^{\textcolor{red}{\scriptsize +18.52\%}}$} \\
\midrule[0.5pt]
Muddit     & 0.98 & 0.72 & 0.54 & 0.82 & 0.19 & 0.41 & 0.61 \\
\quad + Best of $N$    & 0.98 & 0.72 & 0.55 & 0.84 & 0.21 & 0.42 & 0.62 \\
\quad + Rewrite    & 0.98 & 0.71 & 0.56 & 0.83 & 0.23 & 0.42 & 0.62 \\
\quad + dMLLM-TTS    & 0.99 & 0.76 & 0.62 & 0.88 & 0.25 & 0.44 & 0.66 \\
\quad + \textbf{Semantic Compass}       & 0.98\rlap{$^{\textcolor{red}{\scriptsize +0.00\%}}$} & 0.73\rlap{$^{\textcolor{red}{\scriptsize +1.39\%}}$} & 0.60\rlap{$^{\textcolor{red}{\scriptsize +11.11\%}}$} & 0.86\rlap{$^{\textcolor{red}{\scriptsize +4.88\%}}$} & 0.28\rlap{$^{\textcolor{red}{\scriptsize +47.37\%}}$} & 0.47\rlap{$^{\textcolor{red}{\scriptsize +14.63\%}}$} & 0.65\rlap{$^{\textcolor{red}{\scriptsize +6.56\%}}$} \\
\bottomrule[1pt]
\end{tabular}
\vspace{-0cm}
\end{table*}

Existing studies~\cite{zhang2025enhancing,choi2022perception, liu2024faster,hertz2022prompt,luo2023diffusion} indicate that diffusion models establish primary semantic concepts during the early denoising stage. We therefore inject the residual $\mathbf{r}$ into  the early denoising timesteps of the next attempt, replacing the condition at timestep $t$ with $E(P)+\lambda_t\mathbf{r}$, where injection strength $\lambda_t>0$ for early timesteps and $\lambda_t=0$ otherwise. The classifier-free guidance prediction is then
\begin{equation}
\begin{aligned}
    \hat{f}_{\theta}(z_t,t)
    &=
    f_{\theta}(z_t,t,\phi) \\
    &+ w\bigl(f_{\theta}(z_t,t,E(P)+\lambda_t\mathbf{r}) - f_{\theta}(z_t,t,\phi)\bigr),
\end{aligned}
\end{equation}
where $\phi$ is unconditional condition, $w$ is guidance scale, and $f_{\theta}$ is generation branch's prediction (noise or velocity for continuous diffusion, token logits for masked diffusion). The process repeats until the attributes are consistent or the maximum number of attempts is reached.

\section{Experiment}
\subsection{Experiment Settings}

\paragraph{Models and Benchmarks.} We select three representative open-source UMDMs with different architectures as base models: LLaDA-o-8B~\cite{you2026llada}, MMaDA-8B~\cite{yang2025mmada}, and Muddit-1B~\cite{shi2025muddit}. We mainly evaluate the semantic faithfulness of image generation using GenEval~\cite{ghosh2023geneval} and DPGBench~\cite{hu2024ella}. To measure computational efficiency, we jointly analyze wall-time and performance. More details of benchmarks and models are provided in the supplementary material.

\paragraph{Implementation Details.} We follow the official inference settings of each model, using 50 steps for LLaDA-o and 32 steps for MMaDA and Muddit, with $\lambda_t$ set equal to the official guidance scale $w$ of each model. Our Semantic Compass allows up to three generation attempts, adopting Replace and Repeat for the second and third attempts, respectively, with residual injection at the first 10 steps. All quantitative results are obtained at 512$\times$512 resolution, while the visualizations are generated at 1024$\times$1024, and all experiments are conducted on an NVIDIA A100 40GB GPU.

\begin{table*}[t]
\centering
\small
\setlength{\tabcolsep}{12.4pt}
\caption{Comparison of diffusion-based models with ours on DPGBench at $512\times512$px.}
\vspace{-0.2cm}
\label{tab:dpgbench_main}
\begin{tabular}{lcccccc}
\toprule
\textbf{Method} & \textbf{Global} & \textbf{Entity} & \textbf{Attribute} & \textbf{Relation} & \textbf{Other} & \textbf{Overall} \\
\midrule
LLaDA-o$^{\diamondsuit}$   & 83.53 & 92.19 & 90.25 & 93.80 & 84.87 & 86.91 \\
\quad + \textbf{Semantic Compass}   & 84.07\rlap{$^{\textcolor{red}{\scriptsize +0.65\%}}$}
& 92.68\rlap{$^{\textcolor{red}{\scriptsize +0.53\%}}$}
& 91.02\rlap{$^{\textcolor{red}{\scriptsize +0.85\%}}$}
& 94.94\rlap{$^{\textcolor{red}{\scriptsize +1.22\%}}$}
& 86.23\rlap{$^{\textcolor{red}{\scriptsize +1.60\%}}$}
& 87.94\rlap{$^{\textcolor{red}{\scriptsize +1.19\%}}$} \\
\midrule
MMaDA$^{\heartsuit}$      & 77.52 & 77.50 & 77.69 & 81.56 & 63.13 & 70.51 \\
\quad + \textbf{Semantic Compass}            & 79.27\rlap{$^{\textcolor{red}{\scriptsize +2.26\%}}$}
& 77.83\rlap{$^{\textcolor{red}{\scriptsize +0.43\%}}$}
& 78.51\rlap{$^{\textcolor{red}{\scriptsize +1.06\%}}$}
& 83.22\rlap{$^{\textcolor{red}{\scriptsize +2.04\%}}$}
& 64.71\rlap{$^{\textcolor{red}{\scriptsize +2.50\%}}$}
& 71.73\rlap{$^{\textcolor{red}{\scriptsize +1.73\%}}$} \\
\midrule
Muddit     & 82.14 & 84.39 & 84.53 & 90.36 & 60.66 & 78.69 \\
\quad + Best of $N$ & 82.31 & 83.99 & 84.28 & 90.70 & 60.50 & 79.04 \\
\quad + Rewrite & 82.31 & 84.41 & 84.48 & 90.93 & 61.34 & 79.36 \\
\quad + dMLLM-TTS & 84.15 & 85.61 & 86.29 & 92.06 & 62.18 & 80.73 \\
\quad + \textbf{Semantic Compass}            & 83.54\rlap{$^{\textcolor{red}{\scriptsize +1.70\%}}$}
& 85.90\rlap{$^{\textcolor{red}{\scriptsize +1.79\%}}$}
& 86.09\rlap{$^{\textcolor{red}{\scriptsize +1.85\%}}$}
& 91.38\rlap{$^{\textcolor{red}{\scriptsize +1.13\%}}$}
& 62.18\rlap{$^{\textcolor{red}{\scriptsize +2.51\%}}$}
& 80.09\rlap{$^{\textcolor{red}{\scriptsize +1.78\%}}$} \\

\bottomrule
\end{tabular}
\vspace{-0.1cm}
\end{table*}

\begin{table*}[t]
\centering
\small
\caption{Effect of understanding branch capability on GenEval, using Qwen2.5-VL-7B-Instruct as an external verifier.}
\vspace{-0.2cm}
\label{tab:qwen_ablation}
\begin{tabular}{lccccccc}
\toprule
Method & Single Obj. & Two Obj. & Counting & Colors & Position & Color Attr. & Overall \\
\midrule
Muddit & 0.98 & 0.72 & 0.54 & 0.82 & 0.19 & 0.41 & 0.61 \\
\quad + Semantic Compass & 0.98 & 0.73 & 0.60 & 0.86 & 0.28 & 0.47 & 0.65 \\
\quad + Qwen2.5-VL + Semantic Compass  & 0.98 & \textbf{0.76} & \textbf{0.63} & \textbf{0.89} & \textbf{0.34} & \textbf{0.52} & \textbf{0.69} \\
\bottomrule
\end{tabular}
\vspace{-0.2cm}
\end{table*}

\subsection{Main Results}
\paragraph{Overall Generation Improvement.}
As shown in Tables~\ref{tab:geneval_unified} and~\ref{tab:dpgbench_main}, Semantic Compass consistently improves all three UMDMs on both benchmarks, regardless of their image modeling paradigm (continuous or discrete masked diffusion) and model scale. On GenEval, the gains are most pronounced in Position, Color Attribution, and Counting, which require correct spatial relations, attribute bindings, and object counts, exactly the attributes that the self-check identifies and the residual corrects. On DPGBench, whose dense prompts go far beyond the four parsed attribute types, Semantic Compass still improves every dimension, indicating that the correction does not compromise the remaining content of the prompt. Notably, LLaDA-o with Semantic Compass reaches 0.89 on GenEval, surpassing all compared AR-based models.

\paragraph{Comparison with Other TTS Methods.}
As shown in Tables~\ref{tab:geneval_unified} and~\ref{tab:dpgbench_main}, Semantic Compass outperforms both score-based selection (Best of $N$) and text-based revision (Rewrite) in all evaluated settings. These results support our analysis that a targeted corrective signal in the conditioning space is more effective than selecting among candidates or rewriting the prompt. dMLLM-TTS achieves higher overall scores on MMaDA and Muddit, but it relies on 32 trajectories, whereas Semantic Compass uses at most three generation attempts. Even under this much smaller budget, Semantic Compass remains competitive and even surpasses dMLLM-TTS on Position and Color Attribution for Muddit. We will further explain this phenomenon in the efficiency analysis section.

\begin{figure}[h]
    \centering
    \includegraphics[width=1\linewidth]{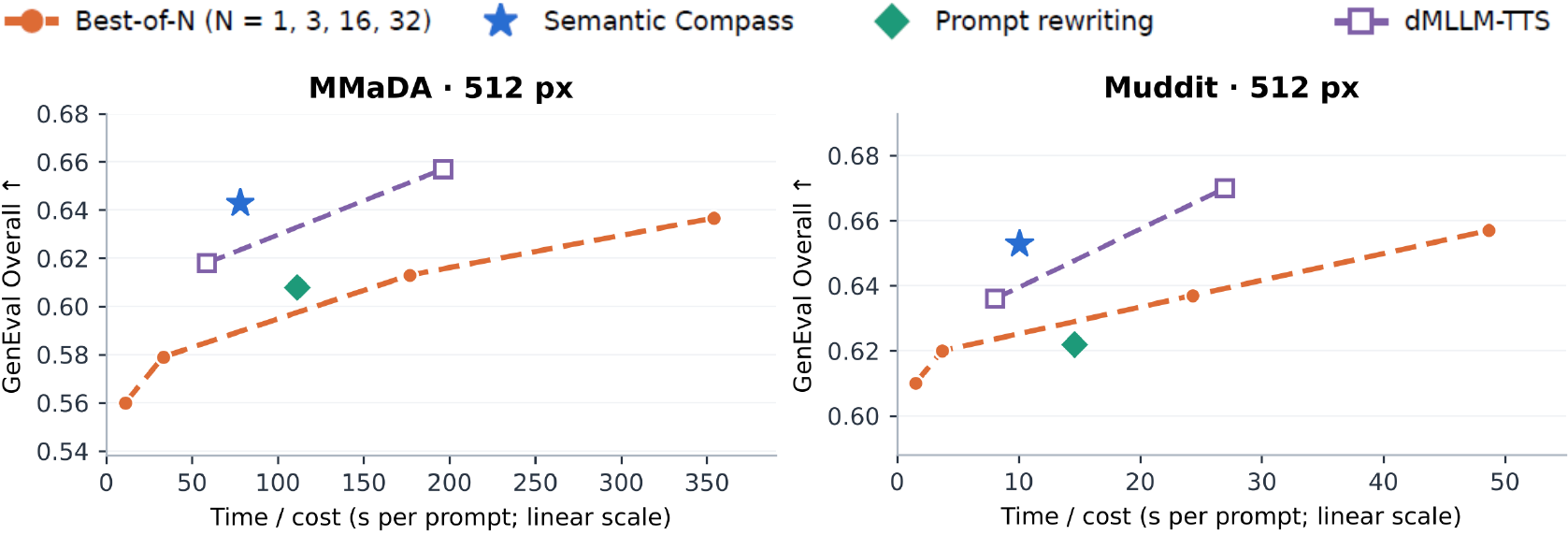}
        \vspace{-0.5cm}
    \caption{Performance--efficiency trade-off on GenEval. Best-of-$N$ uses $N = 1, 3, 16, 32$, and dMLLM-TTS uses $T = 16, 32$.}
    \label{fig:tradeoff}
    \vspace{-0.4cm}
\end{figure}

\paragraph{Efficiency Analysis.}
Figure~\ref{fig:tradeoff} plots the GenEval overall score against the inference time per prompt on Muddit and MMaDA. Semantic Compass lies above the curves of all compared methods, achieving the best performance--efficiency trade-off. Best-of-$N$ improves only slowly as $N$ increases, likely because independent samples tend to concentrate on a few dominant modes, echoing the limited exploration observed in LLM reasoning~\cite{wan2026dsdr}. In contrast, Semantic Compass matches or exceeds Best-of-32 with roughly one fifth of its time, showing that a targeted correction is far more efficient than blind exploration. Prompt rewriting takes more time than Semantic Compass yet yields lower scores. Compared with dMLLM-TTS, Semantic Compass clearly outperforms it at a similar cost ($T{=}16$), whereas dMLLM-TTS surpasses Semantic Compass only at $T{=}32$, which takes more than twice the time. This explains the higher scores of dMLLM-TTS in Table~\ref{tab:geneval_unified}: its advantage comes from a much larger computational budget rather than from more effective feedback.

\subsection{Ablation and Analysis}
\paragraph{Effect of Maximum Attempts.}
As shown in Table~\ref{tab:maxattempt}, increasing the maximum number of attempts from one (\ie, vanilla generation) to three raises the GenEval overall score of LLaDA-o from 0.816 to 0.887, as each attempt corrects the inconsistent attributes remaining from the previous one. Further attempts bring only marginal gains (+0.007 each) at additional inference cost, so we set the maximum number of attempts to three by default.

\begin{table}[h]
\centering
\vspace{-0.2cm}
\setlength{\tabcolsep}{9.0pt}
\caption{Ablation study on the maximum attempts on GenEval.}
\vspace{-0.2cm}
\label{tab:maxattempt}
\resizebox{\linewidth}{!}{
\begin{tabular}{lccccc}
\toprule
\textbf{Max Attempts} & \textbf{1} & \textbf{2} & \textbf{3} & \textbf{4} & \textbf{5} \\
\midrule
LLaDA-o & 0.816 & 0.847 & 0.887 & 0.894 & 0.901 \\
\bottomrule
\end{tabular}
}
\vspace{-0.5cm}
\end{table}

\paragraph{Effect of Understanding Branch Capability.} Since the self-check relies on the understanding branch, we replace Muddit's built-in understanding branch with Qwen2.5-VL-7B-Instruct~\cite{wang2024qwen2} as an external verifier while keeping the generation branch unchanged. As shown in Table~\ref{tab:qwen_ablation}, the built-in branch already raises GenEval Overall from 0.61 to 0.65 without any external model, and the stronger verifier further raises it to 0.69, with the largest additional gains on Position and Color Attr. This indicates that a more reliable self-check yields more accurate residuals, so the gains of Semantic Compass can be expected to grow as the understanding ability of UMDMs improves.

\begin{figure*}[t]
    \centering
    \includegraphics[width=1\linewidth]{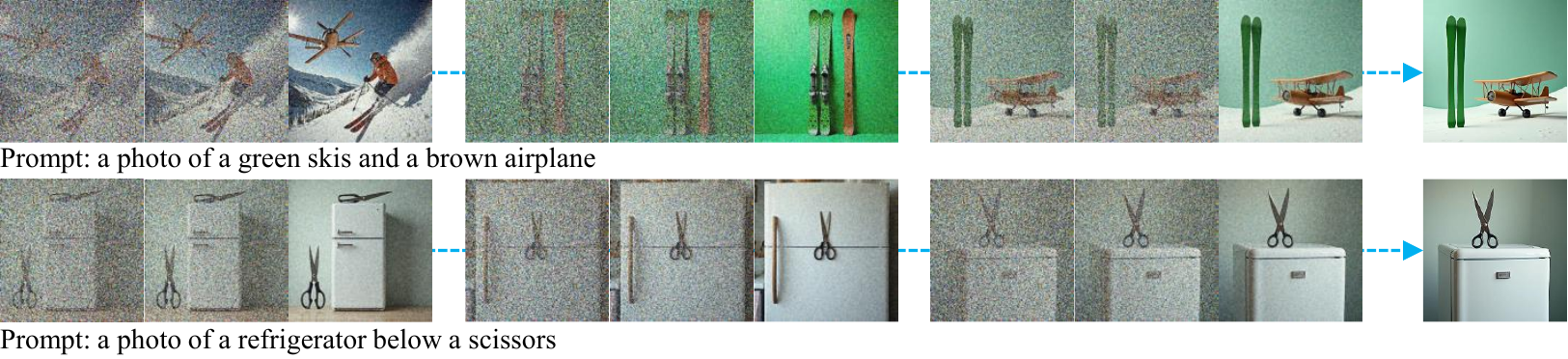}
        \vspace{-0.7cm}
    \caption{Visualization of the generation process on LLaDA-o (1024px, 50 denoising steps).}
    \label{fig:process}
    \vspace{-0.0cm}
\end{figure*}

\begin{figure*}[t]
    \centering
    \includegraphics[width=1.\linewidth]{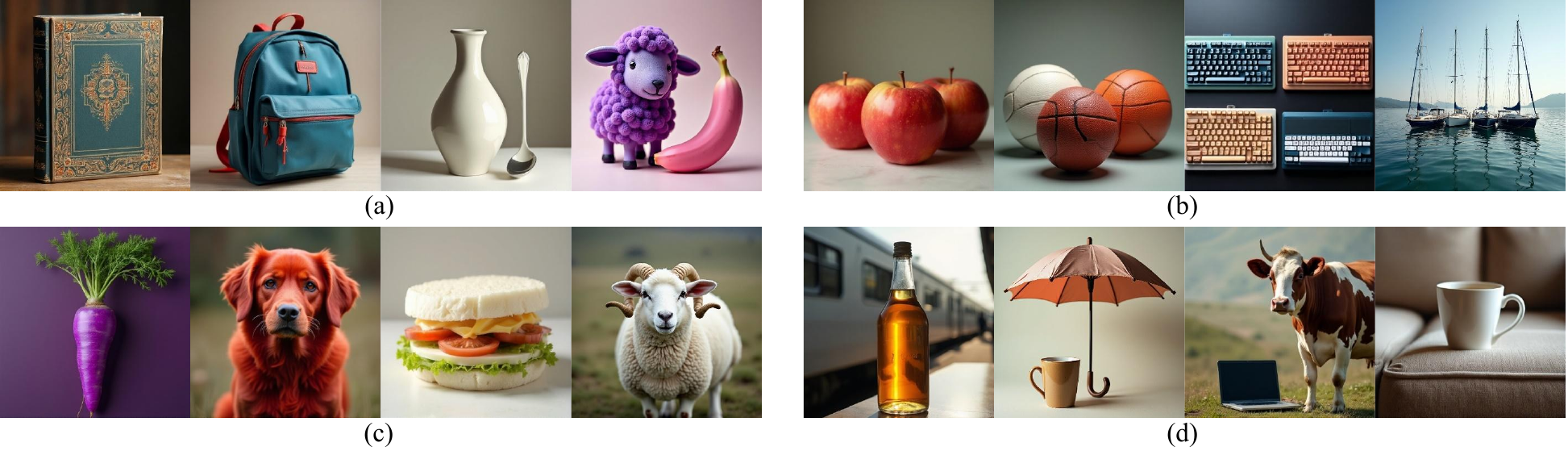}
    \vspace{-0.7cm}
    \caption{Failure cases of the GenEval evaluation: (a) object, (b) counting, (c) color, and (d) position.}
    \label{fig:failure_case}
     \vspace{-0.2cm}
\end{figure*}

\paragraph{Ablation on the Semantic Attribute Residual.} We compare our semantic attribute residual with two variants in Table~\ref{tab:ablation_residual}. Direct emphasis, which strengthens the target attributes without a contrastive prompt, lowers GenEval Overall from 0.887 to 0.859, and full residual, which is not localized to the inconsistent attributes, further lowers it to 0.847, showing that both the contrastive direction and the localization are essential. Still, both variants outperform Best-of-3 (0.831), confirming that correction is more effective than selection.

\begin{table}[t]
\centering
\small
\caption{Ablation on the semantic attribute residual on GenEval.}
\vspace{-0.2cm}
\label{tab:ablation_residual}
\resizebox{\linewidth}{!}{
\begin{tabular}{lc}
\toprule
Method & GenEval Overall \\
\midrule
LLaDA-o (Best-of-3) & 0.831 \\
LLaDA-o + Full residual & 0.847 \\
LLaDA-o + Direct emphasis & 0.859 \\
\rowcolor{lightblue}LLaDA-o + Semantic attribute residual (Ours) & \textbf{0.887} \\
\bottomrule
    \end{tabular}}
\vspace{-0.5cm}
\end{table}

\subsection{Visualization}

\textbf{Visual Comparison.} Figure~\ref{teaser} compares the outputs of LLaDA-o with and without Semantic Compass on three compositional prompts. The vanilla model violates the constraints on position, color binding, and counting, whereas Semantic Compass identifies the inconsistent attributes through self-check and corrects them with the semantic attribute residual, reaching a prompt-faithful output within at most three attempts.

\paragraph{Generation Process Visualization.} 
Figure~\ref{fig:process} shows the denoising states at steps 20, 28, and 35 in each attempt on two GenEval prompts that vanilla LLaDA-o fails. Semantic errors such as wrong color binding and wrong spatial relations already emerge at early steps, and each self-check detects the remaining inconsistent attributes so that the residual corrects them in the next attempt, until the output becomes prompt-faithful.

\paragraph{GenEval Evaluation Failure Cases.} 
Figure~\ref{fig:failure_case} shows failure cases of the GenEval evaluation across object, counting, color, and position, where generated images satisfy the prompt but get incorrect evaluations, suggesting that GenEval scores may underestimate the true performance of our method due to systematic limitations in handling compositionally complex prompts.

\section{Conclusion}
We propose Semantic Compass, a training-free self-check TTS framework for UMDMs that returns feedback as a direction in the conditioning space rather than a score or text. It identifies inconsistent attributes between the prompt and the intermediate image via the understanding branch, and converts them into a semantic attribute residual that steers the next attempt with controllable direction and strength while leaving the original prompt intact. Experiments on three diverse UMDMs show consistent gains on GenEval and DPGBench and a better performance--efficiency trade-off than both score-based selection and text-based revision.

{
    \small
    \bibliographystyle{ieeenat_fullname}
    \bibliography{main}

@String(CVPR= {IEEE Conf. Comput. Vis. Pattern Recog.})

@String(ICCV= {Int. Conf. Comput. Vis.})

@String(CVPR  = {CVPR})

@String(ICCV  = {ICCV})

@article{chen2023pixart,
  title={Pixart-$alpha$: Fast training of diffusion transformer for photorealistic text-to-image synthesis},
  author={Chen, Junsong and Yu, Jincheng and Ge, Chongjian and Yao, Lewei and Xie, Enze and Wu, Yue and Wang, Zhongdao and Kwok, James and Luo, Ping and Lu, Huchuan and others},
  journal={arXiv preprint arXiv:2310.00426},
  year={2023}
}

@article{xie2025sana,
  title={Sana 1.5: Efficient scaling of training-time and inference-time compute in linear diffusion transformer},
  author={Xie, Enze and Chen, Junsong and Zhao, Yuyang and Yu, Jincheng and Zhu, Ligeng and Wu, Chengyue and Lin, Yujun and Zhang, Zhekai and Li, Muyang and Chen, Junyu and others},
  journal={arXiv preprint arXiv:2501.18427},
  year={2025}
}

@article{xie2025reconstruction,
  title={Reconstruction alignment improves unified multimodal models},
  author={Xie, Ji and Darrell, Trevor and Zettlemoyer, Luke and Wang, XuDong},
  journal={arXiv preprint arXiv:2509.07295},
  year={2025}
}

@article{han2025turning,
  title={Turning internal gap into self-improvement: Promoting the generation-understanding unification in mllms},
  author={Han, Yujin and Chen, Hao and Han, Andi and Wang, Zhiheng and Liu, Xinyu and Zhang, Yingya and Zhang, Shiwei and Zou, Difan},
  journal={arXiv preprint arXiv:2507.16663},
  year={2025}
}

@article{han2026unicorn,
  title={UniCorn: Towards Self-Improving Unified Multimodal Models through Self-Generated Supervision},
  author={Han, Ruiyan and Fang, Zhen and Sun, XinYu and Ma, Yuchen and Wang, Ziheng and Zeng, Yu and Chen, Zehui and Chen, Lin and Huang, Wenxuan and Xu, Wei-Jie and others},
  journal={arXiv preprint arXiv:2601.03193},
  year={2026}
}

@article{sun2026rethinking,
  title={Rethinking UMM Visual Generation: Masked Modeling for Efficient Image-Only Pre-training},
  author={Sun, Peng and Xie, Jun and Lin, Tao},
  journal={arXiv preprint arXiv:2603.16139},
  year={2026}
}

@article{xin2025dmllm,
  title={dMLLM-TTS: Self-Verified and Efficient Test-Time Scaling for Diffusion Multi-Modal Large Language Models},
  author={Xin, Yi and Luo, Siqi and Qin, Qi and Chen, Haoxing and Zhu, Kaiwen and Zhang, Zhiwei and He, Yangfan and Zhang, Rongchao and Bai, Jinbin and Cao, Shuo and others},
  journal={arXiv preprint arXiv:2512.19433},
  year={2025}
}

@inproceedings{zhuo2025reflection,
  title={From reflection to perfection: Scaling inference-time optimization for text-to-image diffusion models via reflection tuning},
  author={Zhuo, Le and Zhao, Liangbing and Paul, Sayak and Liao, Yue and Zhang, Renrui and Xin, Yi and Gao, Peng and Elhoseiny, Mohamed and Li, Hongsheng},
  booktitle={Proceedings of the IEEE/CVF International Conference on Computer Vision},
  pages={15329--15339},
  year={2025}
}

@article{chen2025tts,
  title={Tts-var: A test-time scaling framework for visual auto-regressive generation},
  author={Chen, Zhekai and Chu, Ruihang and Chen, Yukang and Zhang, Shiwei and Wei, Yujie and Zhang, Yingya and Liu, Xihui},
  journal={arXiv preprint arXiv:2507.18537},
  year={2025}
}

@article{xu2023imagereward,
  title={Imagereward: Learning and evaluating human preferences for text-to-image generation},
  author={Xu, Jiazheng and Liu, Xiao and Wu, Yuchen and Tong, Yuxuan and Li, Qinkai and Ding, Ming and Tang, Jie and Dong, Yuxiao},
  journal={Advances in Neural Information Processing Systems},
  volume={36},
  pages={15903--15935},
  year={2023}
}

@inproceedings{ramesh2021zero,
  title={Zero-shot text-to-image generation},
  author={Ramesh, Aditya and Pavlov, Mikhail and Goh, Gabriel and Gray, Scott and Voss, Chelsea and Radford, Alec and Chen, Mark and Sutskever, Ilya},
  booktitle={International conference on machine learning},
  pages={8821--8831},
  year={2021},
  organization={Pmlr}
}

@article{yu2022scaling,
  title={Scaling autoregressive models for content-rich text-to-image generation},
  author={Yu, Jiahui and Xu, Yuanzhong and Koh, Jing Yu and Luong, Thang and Baid, Gunjan and Wang, Zirui and Vasudevan, Vijay and Ku, Alexander and Yang, Yinfei and Ayan, Burcu Karagol and others},
  journal={arXiv preprint arXiv:2206.10789},
  volume={2},
  number={3},
  pages={5},
  year={2022}
}

@article{ding2021cogview,
  title={Cogview: Mastering text-to-image generation via transformers},
  author={Ding, Ming and Yang, Zhuoyi and Hong, Wenyi and Zheng, Wendi and Zhou, Chang and Yin, Da and Lin, Junyang and Zou, Xu and Shao, Zhou and Yang, Hongxia and others},
  journal={Advances in neural information processing systems},
  volume={34},
  pages={19822--19835},
  year={2021}
}

@inproceedings{wang2022ofa,
  title={Ofa: Unifying architectures, tasks, and modalities through a simple sequence-to-sequence learning framework},
  author={Wang, Peng and Yang, An and Men, Rui and Lin, Junyang and Bai, Shuai and Li, Zhikang and Ma, Jianxin and Zhou, Chang and Zhou, Jingren and Yang, Hongxia},
  booktitle={International conference on machine learning},
  pages={23318--23340},
  year={2022},
  organization={PMLR}
}

@article{lu2022unified,
  title={Unified-io: A unified model for vision, language, and multi-modal tasks},
  author={Lu, Jiasen and Clark, Christopher and Zellers, Rowan and Mottaghi, Roozbeh and Kembhavi, Aniruddha},
  journal={arXiv preprint arXiv:2206.08916},
  year={2022}
}

@article{team2024chameleon,
  title={Chameleon: Mixed-modal early-fusion foundation models},
  author={Team, Chameleon},
  journal={arXiv preprint arXiv:2405.09818},
  year={2024}
}

@inproceedings{zhang2025enhancing,
  title={Enhancing text-to-image diffusion transformer via split-text conditioning},
  author={Zhang, Yu and Zhou, Jialei and Li, Xinchen and Zhang, Qi and Wan, Zhongwei and Miao, Duoqian and Wang, Changwei and Cao, Longbing},
  booktitle={The Thirty-ninth Annual Conference on Neural Information Processing Systems},
  year={2025}
}

@article{wang2025remasking,
  title={Remasking discrete diffusion models with inference-time scaling},
  author={Wang, Guanghan and Schiff, Yair and Sahoo, Subham Sekhar and Kuleshov, Volodymyr},
  journal={arXiv preprint arXiv:2503.00307},
  year={2025}
}

@article{huang2025don,
  title={Don't Settle Too Early: Self-Reflective Remasking for Diffusion Language Models},
  author={Huang, Zemin and Wang, Yuhang and Chen, Zhiyang and Qi, Guo-Jun},
  journal={arXiv preprint arXiv:2509.23653},
  year={2025}
}

@article{jiang2026raise,
  title={RAISE: Requirement-Adaptive Evolutionary Refinement for Training-Free Text-to-Image Alignment},
  author={Jiang, Liyao and Chen, Ruichen and Gao, Chao and Niu, Di},
  journal={arXiv preprint arXiv:2603.00483},
  year={2026}
}

@article{mounier2025review,
  title={Review, remask, refine (r3): Process-guided block diffusion for text generation},
  author={Mounier, Nikita and Idehpour, Parsa},
  journal={arXiv preprint arXiv:2507.08018},
  year={2025}
}

@article{lyu2025understanding,
  title={Understanding-in-Generation: Reinforcing Generative Capability of Unified Model via Infusing Understanding into Generation},
  author={Lyu, Yuanhuiyi and Wong, Chi Kit and Liao, Chenfei and Jiang, Lutao and Zheng, Xu and Lu, Zexin and Zhang, Linfeng and Hu, Xuming},
  journal={arXiv preprint arXiv:2509.18639},
  year={2025}
}

@article{xie2024show,
  title={Show-o: One single transformer to unify multimodal understanding and generation},
  author={Xie, Jinheng and Mao, Weijia and Bai, Zechen and Zhang, David Junhao and Wang, Weihao and Lin, Kevin Qinghong and Gu, Yuchao and Chen, Zhijie and Yang, Zhenheng and Shou, Mike Zheng},
  journal={arXiv preprint arXiv:2408.12528},
  year={2024}
}

@article{swerdlow2025unified,
  title={Unified multimodal discrete diffusion},
  author={Swerdlow, Alexander and Prabhudesai, Mihir and Gandhi, Siddharth and Pathak, Deepak and Fragkiadaki, Katerina},
  journal={arXiv preprint arXiv:2503.20853},
  year={2025}
}

@article{yang2025mmada,
  title={Mmada: Multimodal large diffusion language models},
  author={Yang, Ling and Tian, Ye and Li, Bowen and Zhang, Xinchen and Shen, Ke and Tong, Yunhai and Wang, Mengdi},
  journal={arXiv preprint arXiv:2505.15809},
  year={2025}
}

@article{shi2025muddit,
  title={Muddit: Liberating generation beyond text-to-image with a unified discrete diffusion model},
  author={Shi, Qingyu and Bai, Jinbin and Zhao, Zhuoran and Chai, Wenhao and Yu, Kaidong and Wu, Jianzong and Song, Shuangyong and Tong, Yunhai and Li, Xiangtai and Li, Xuelong and others},
  journal={arXiv preprint arXiv:2505.23606},
  year={2025}
}

@article{li2025lavida-O,
  title={Lavida-o: Elastic large masked diffusion models for unified multimodal understanding and generation},
  author={Li, Shufan and Gu, Jiuxiang and Liu, Kangning and Lin, Zhe and Wei, Zijun and Grover, Aditya and Kuen, Jason},
  journal={arXiv preprint arXiv:2509.19244},
  year={2025}
}

@article{zhao2025unified,
  title={Unified multimodal understanding and generation models: Advances, challenges, and opportunities},
  author={Zhao, Shanshan and Zhang, Xinjie and Guo, Jintao and Hu, Jiakui and Duan, Lunhao and Fu, Minghao and Chng, Yong Xien and Wang, Guo-Hua and Chen, Qing-Guo and Xu, Zhao and others},
  journal={arXiv preprint arXiv:2505.02567},
  year={2025}
}

@article{snell2024scaling,
  title={Scaling llm test-time compute optimally can be more effective than scaling model parameters},
  author={Snell, Charlie and Lee, Jaehoon and Xu, Kelvin and Kumar, Aviral},
  journal={arXiv preprint arXiv:2408.03314},
  year={2024}
}

@article{jaech2024openai,
  title={Openai o1 system card},
  author={Jaech, Aaron and Kalai, Adam and Lerer, Adam and Richardson, Adam and El-Kishky, Ahmed and Low, Aiden and Helyar, Alec and Madry, Aleksander and Beutel, Alex and Carney, Alex and others},
  journal={arXiv preprint arXiv:2412.16720},
  year={2024}
}

@article{guo2025deepseek,
  title={Deepseek-r1: Incentivizing reasoning capability in llms via reinforcement learning},
  author={Guo, Daya and Yang, Dejian and Zhang, Haowei and Song, Junxiao and Wang, Peiyi and Zhu, Qihao and Xu, Runxin and Zhang, Ruoyu and Ma, Shirong and Bi, Xiao and others},
  journal={arXiv preprint arXiv:2501.12948},
  year={2025}
}

@article{zhang2025survey,
  title={A survey on test-time scaling in large language models: What, how, where, and how well?},
  author={Zhang, Qiyuan and Lyu, Fuyuan and Sun, Zexu and Wang, Lei and Zhang, Weixu and Hua, Wenyue and Wu, Haolun and Guo, Zhihan and Wang, Yufei and Muennighoff, Niklas and others},
  journal={arXiv preprint arXiv:2503.24235},
  year={2025}
}

@article{xin2025lumina,
  title={Lumina-dimoo: An omni diffusion large language model for multi-modal generation and understanding},
  author={Xin, Yi and Qin, Qi and Luo, Siqi and Zhu, Kaiwen and Yan, Juncheng and Tai, Yan and Lei, Jiayi and Cao, Yuewen and Wang, Keqi and Wang, Yibin and others},
  journal={arXiv preprint arXiv:2510.06308},
  year={2025}
}

@article{wang2022self,
  title={Self-consistency improves chain of thought reasoning in language models},
  author={Wang, Xuezhi and Wei, Jason and Schuurmans, Dale and Le, Quoc and Chi, Ed and Narang, Sharan and Chowdhery, Aakanksha and Zhou, Denny},
  journal={arXiv preprint arXiv:2203.11171},
  year={2022}
}

@article{yao2023tree,
  title={Tree of thoughts: Deliberate problem solving with large language models},
  author={Yao, Shunyu and Yu, Dian and Zhao, Jeffrey and Shafran, Izhak and Griffiths, Tom and Cao, Yuan and Narasimhan, Karthik},
  journal={Advances in neural information processing systems},
  volume={36},
  pages={11809--11822},
  year={2023}
}

@article{brown2024large,
  title={Large language monkeys: Scaling inference compute with repeated sampling},
  author={Brown, Bradley and Juravsky, Jordan and Ehrlich, Ryan and Clark, Ronald and Le, Quoc V and R{\'e}, Christopher and Mirhoseini, Azalia},
  journal={arXiv preprint arXiv:2407.21787},
  year={2024}
}

@article{ma2025inference,
  title={Inference-time scaling for diffusion models beyond scaling denoising steps},
  author={Ma, Nanye and Tong, Shangyuan and Jia, Haolin and Hu, Hexiang and Su, Yu-Chuan and Zhang, Mingda and Yang, Xuan and Li, Yandong and Jaakkola, Tommi and Jia, Xuhui and others},
  journal={arXiv preprint arXiv:2501.09732},
  year={2025}
}

@article{madaan2023self,
  title={Self-refine: Iterative refinement with self-feedback},
  author={Madaan, Aman and Tandon, Niket and Gupta, Prakhar and Hallinan, Skyler and Gao, Luyu and Wiegreffe, Sarah and Alon, Uri and Dziri, Nouha and Prabhumoye, Shrimai and Yang, Yiming and others},
  journal={Advances in neural information processing systems},
  volume={36},
  pages={46534--46594},
  year={2023}
}

@article{shinn2023reflexion,
  title={Reflexion: Language agents with verbal reinforcement learning},
  author={Shinn, Noah and Cassano, Federico and Gopinath, Ashwin and Narasimhan, Karthik and Yao, Shunyu},
  journal={Advances in neural information processing systems},
  volume={36},
  pages={8634--8652},
  year={2023}
}

@article{wang2024emu3,
  title={Emu3: Next-token prediction is all you need},
  author={Wang, Xinlong and Zhang, Xiaosong and Luo, Zhengxiong and Sun, Quan and Cui, Yufeng and Wang, Jinsheng and Zhang, Fan and Wang, Yueze and Li, Zhen and Yu, Qiying and others},
  journal={arXiv preprint arXiv:2409.18869},
  year={2024}
}

@inproceedings{muennighoff2025s1,
  title={s1: Simple test-time scaling},
  author={Muennighoff, Niklas and Yang, Zitong and Shi, Weijia and Li, Xiang Lisa and Fei-Fei, Li and Hajishirzi, Hannaneh and Zettlemoyer, Luke and Liang, Percy and Cand{\`e}s, Emmanuel and Hashimoto, Tatsunori B},
  booktitle={Proceedings of the 2025 Conference on Empirical Methods in Natural Language Processing},
  pages={20286--20332},
  year={2025}
}

@inproceedings{khan2025test,
  title={Test-time prompt refinement for text-to-image models},
  author={Khan, Mohammed Abdul Hafeez and Jain, Yash and Bhattacharyya, Siddhartha and Vineet, Vibhav},
  booktitle={Proceedings of the IEEE/CVF International Conference on Computer Vision},
  pages={6506--6516},
  year={2025}
}

@article{wu2025visualprompter,
  title={VisualPrompter: Prompt Optimization with Visual Feedback for Text-to-Image Synthesis},
  author={Wu, Shiyu and Sun, Mingzhen and Wang, Weining and Wang, Yequan and Liu, Jing},
  journal={arXiv preprint arXiv:2506.23138},
  year={2025}
}

@article{jeong2025culture,
  title={Culture-TRIP: Culturally-aware text-to-image generation with iterative prompt refinement},
  author={Jeong, Suchae and Choi, Inseong and Yun, Youngsik and Kim, Jihie},
  journal={arXiv preprint arXiv:2502.16902},
  year={2025}
}

@inproceedings{subramani2022extracting,
  title={Extracting latent steering vectors from pretrained language models},
  author={Subramani, Nishant and Suresh, Nivedita and Peters, Matthew E},
  booktitle={Findings of the Association for Computational Linguistics: ACL 2022},
  pages={566--581},
  year={2022}
}

@article{turner2023steering,
  title={Steering language models with activation engineering},
  author={Turner, Alexander Matt and Thiergart, Lisa and Leech, Gavin and Udell, David and Vazquez, Juan J and Mini, Ulisse and MacDiarmid, Monte},
  journal={arXiv preprint arXiv:2308.10248},
  year={2023}
}

@article{you2026llada,
  title={LLaDA-o: An Effective and Length-Adaptive Omni Diffusion Model},
  author={You, Zebin and Zhang, Xiaolu and Zhou, Jun and Li, Chongxuan and Wen, Ji-Rong},
  journal={arXiv preprint arXiv:2603.01068},
  year={2026}
}

@article{li2023inference,
  title={Inference-time intervention: Eliciting truthful answers from a language model},
  author={Li, Kenneth and Patel, Oam and Vi{\'e}gas, Fernanda and Pfister, Hanspeter and Wattenberg, Martin},
  journal={Advances in Neural Information Processing Systems},
  volume={36},
  pages={41451--41530},
  year={2023}
}

@article{panickssery2023steering,
  title={Steering llama 2 via contrastive activation addition},
  author={Panickssery, Nina and Gabrieli, Nick and Schulz, Julian and Tong, Meg and Hubinger, Evan and Turner, Alexander Matt},
  journal={arXiv preprint arXiv:2312.06681},
  year={2023}
}

@article{ghosh2023geneval,
  title={Geneval: An object-focused framework for evaluating text-to-image alignment},
  author={Ghosh, Dhruba and Hajishirzi, Hannaneh and Schmidt, Ludwig},
  journal={Advances in Neural Information Processing Systems},
  volume={36},
  pages={52132--52152},
  year={2023}
}

@article{hu2024ella,
  title={Ella: Equip diffusion models with llm for enhanced semantic alignment},
  author={Hu, Xiwei and Wang, Rui and Fang, Yixiao and Fu, Bin and Cheng, Pei and Yu, Gang},
  journal={arXiv preprint arXiv:2403.05135},
  year={2024}
}

@article{ge2024seed,
  title={Seed-x: Multimodal models with unified multi-granularity comprehension and generation},
  author={Ge, Yuying and Zhao, Sijie and Zhu, Jinguo and Ge, Yixiao and Yi, Kun and Song, Lin and Li, Chen and Ding, Xiaohan and Shan, Ying},
  journal={arXiv preprint arXiv:2404.14396},
  year={2024}
}

@article{chen2025janus,
  title={Janus-pro: Unified multimodal understanding and generation with data and model scaling},
  author={Chen, Xiaokang and Wu, Zhiyu and Liu, Xingchao and Pan, Zizheng and Liu, Wen and Xie, Zhenda and Yu, Xingkai and Ruan, Chong},
  journal={arXiv preprint arXiv:2501.17811},
  year={2025}
}

@article{deng2025emerging,
  title={Emerging properties in unified multimodal pretraining},
  author={Deng, Chaorui and Zhu, Deyao and Li, Kunchang and Gou, Chenhui and Li, Feng and Wang, Zeyu and Zhong, Shu and Yu, Weihao and Nie, Xiaonan and Song, Ziang and others},
  journal={arXiv preprint arXiv:2505.14683},
  year={2025}
}

@article{wang2024qwen2,
  title={Qwen2-vl: Enhancing vision-language model's perception of the world at any resolution},
  author={Wang, Peng and Bai, Shuai and Tan, Sinan and Wang, Shijie and Fan, Zhihao and Bai, Jinze and Chen, Keqin and Liu, Xuejing and Wang, Jialin and Ge, Wenbin and others},
  journal={arXiv preprint arXiv:2409.12191},
  year={2024}
}

@article{singh2023divide,
  title={Divide, evaluate, and refine: Evaluating and improving text-to-image alignment with iterative vqa feedback},
  author={Singh, Jaskirat and Zheng, Liang},
  journal={Advances in Neural Information Processing Systems},
  volume={36},
  pages={70799--70811},
  year={2023}
}

@inproceedings{wu2024self,
  title={Self-correcting llm-controlled diffusion models},
  author={Wu, Tsung-Han and Lian, Long and Gonzalez, Joseph E and Li, Boyi and Darrell, Trevor},
  booktitle={Proceedings of the IEEE/CVF Conference on Computer Vision and Pattern Recognition},
  pages={6327--6336},
  year={2024}
}

@inproceedings{hessel2021clipscore,
  title={Clipscore: A reference-free evaluation metric for image captioning},
  author={Hessel, Jack and Holtzman, Ari and Forbes, Maxwell and Le Bras, Ronan and Choi, Yejin},
  booktitle={Proceedings of the 2021 conference on empirical methods in natural language processing},
  pages={7514--7528},
  year={2021}
}

@inproceedings{choi2022perception,
  title={Perception prioritized training of diffusion models},
  author={Choi, Jooyoung and Lee, Jungbeom and Shin, Chaehun and Kim, Sungwon and Kim, Hyunwoo and Yoon, Sungroh},
  booktitle={Proceedings of the IEEE/CVF conference on computer vision and pattern recognition},
  pages={11472--11481},
  year={2022}
}

@article{liu2024faster,
  title={Faster diffusion via temporal attention decomposition},
  author={Liu, Haozhe and Zhang, Wentian and Xie, Jinheng and Faccio, Francesco and Xu, Mengmeng and Xiang, Tao and Shou, Mike Zheng and Perez-Rua, Juan-Manuel and Schmidhuber, J{\"u}rgen},
  journal={arXiv preprint arXiv:2404.02747},
  year={2024}
}

@article{luo2023diffusion,
  title={Diffusion hyperfeatures: Searching through time and space for semantic correspondence},
  author={Luo, Grace and Dunlap, Lisa and Park, Dong Huk and Holynski, Aleksander and Darrell, Trevor},
  journal={Advances in Neural Information Processing Systems},
  volume={36},
  pages={47500--47510},
  year={2023}
}

@article{hertz2022prompt,
  title={Prompt-to-prompt image editing with cross attention control},
  author={Hertz, Amir and Mokady, Ron and Tenenbaum, Jay and Aberman, Kfir and Pritch, Yael and Cohen-Or, Daniel},
  journal={arXiv preprint arXiv:2208.01626},
  year={2022}
}

@article{nie2026large,
  title={Large language diffusion models},
  author={Nie, Shen and Zhu, Fengqi and You, Zebin and Zhang, Xiaolu and Ou, Jingyang and Hu, Jun and Zhou, Jun and Lin, Yankai and Wen, Ji-Rong and Li, Chongxuan},
  journal={Advances in Neural Information Processing Systems},
  volume={38},
  pages={50608--50646},
  year={2026}
}

@inproceedings{chang2022maskgit,
  title={Maskgit: Masked generative image transformer},
  author={Chang, Huiwen and Zhang, Han and Jiang, Lu and Liu, Ce and Freeman, William T},
  booktitle={2022 IEEE/CVF Conference on Computer Vision and Pattern Recognition (CVPR)},
  pages={11305--11315},
  year={2022},
  organization={IEEE}
}

@article{tang2026endogenous,
  title={Endogenous reprompting: Self-evolving cognitive alignment for unified multimodal models},
  author={Tang, Zhenchen and Yang, Songlin and Wang, Zichuan and Peng, Bo and Li, Yang and Dong, Beibei and Dong, Jing},
  journal={arXiv preprint arXiv:2601.20305},
  year={2026}
}

@inproceedings{wu2025vila,
  title={Vila-u: a unified foundation model integrating visual understanding and generation},
  author={Wu, Yecheng and Zhang, Zhuoyang and Chen, Junyu and Tang, Haotian and Li, Dacheng and Fang, Yunhao and Zhu, Ligeng and Xie, Enze and Yin, Hongxu and Yi, Li and others},
  booktitle={International Conference on Learning Representations},
  volume={2025},
  pages={93620--93638},
  year={2025}
}

@inproceedings{li2025reflect,
  title={Reflect-dit: Inference-time scaling for text-to-image diffusion transformers via in-context reflection},
  author={Li, Shufan and Kallidromitis, Konstantinos and Gokul, Akash and Koneru, Arsh and Kato, Yusuke and Kozuka, Kazuki and Grover, Aditya},
  booktitle={2025 IEEE/CVF International Conference on Computer Vision (ICCV)},
  pages={15657--15668},
  year={2025},
  organization={IEEE}
}

@article{jiang2026free,
  title={Free Lunch for Unified Multimodal Models: Enhancing Generation via Reflective Rectification with Inherent Understanding},
  author={Jiang, Yibo and Wu, Tao and Jiang, Rui and Lu, Yehao and Cai, Chaoxiang and Qin, Zequn and Li, Xi},
  journal={arXiv preprint arXiv:2604.13540},
  year={2026}
}

@article{tian2026unigen,
  title={Unigen: Enhanced training \& test-time strategies for unified multimodal understanding and generation},
  author={Tian, Rui and Gao, Mingfei and Xu, Mingze and Hu, Jiaming and Lu, Jiasen and Wu, Zuxuan and Yang, Yinfei and Dehghan, Afshin},
  journal={Advances in Neural Information Processing Systems},
  volume={38},
  pages={152386--152415},
  year={2026}
}

@article{chen2026unit,
  title={Unit: Unified multimodal chain-of-thought test-time scaling},
  author={Chen, Leon Liangyu and Ma, Haoyu and Fan, Zhipeng and Huang, Ziqi and Sinha, Animesh and Dai, Xiaoliang and Wang, Jialiang and He, Zecheng and Yang, Jianwei and Li, Chunyuan and others},
  journal={arXiv preprint arXiv:2602.12279},
  year={2026}
}

@article{karthik2023if,
  title={If at first you don't succeed, try, try again: Faithful diffusion-based text-to-image generation by selection},
  author={Karthik, Shyamgopal and Roth, Karsten and Mancini, Massimiliano and Akata, Zeynep},
  journal={arXiv preprint arXiv:2305.13308},
  year={2023}
}

@article{zhang2026swordsman,
  title={Swordsman: Entropy-Driven Adaptive Block Partition for Efficient Diffusion Language Models},
  author={Zhang, Yu and Li, Xinchen and Zhou, Jialei and Ma, Hongnan and Wan, Zhongwei and Shi, Yiwei and Miao, Duoqian and Zhang, Qi and Cao, Longbing},
  journal={arXiv preprint arXiv:2602.04399},
  year={2026}
}

@article{shen2025efficient,
  title={Efficient diffusion models: A survey},
  author={Shen, Hui and Zhang, Jingxuan and Xiong, Boning and Hu, Rui and Chen, Shoufa and Wan, Zhongwei and Wang, Xin and Zhang, Yu and Gong, Zixuan and Bao, Guangyin and others},
  journal={arXiv preprint arXiv:2502.06805},
  year={2025}
}

@inproceedings{zhang2026markovian,
  title={Markovian scale prediction: A new era of visual autoregressive generation},
  author={Zhang, Yu and Liu, Jingyi and Shi, Yiwei and Zhang, Qi and Miao, Duoqian and Wang, Changwei and Cao, Longbing},
  booktitle={Proceedings of the IEEE/CVF Conference on Computer Vision and Pattern Recognition},
  pages={41266--41277},
  year={2026}
}

@article{zhang2026adaptive,
  title={Adaptive visual autoregressive acceleration via dual-linkage entropy analysis},
  author={Zhang, Yu and Liu, Jingyi and Liu, Feng and Miao, Duoqian and Zhang, Qi and Fu, Kexue and Wang, Changwei and Cao, Longbing},
  journal={arXiv preprint arXiv:2602.01345},
  year={2026}
}

@article{zhang2024mlip,
  title={Mlip: Efficient multi-perspective language-image pretraining with exhaustive data utilization},
  author={Zhang, Yu and Zhang, Qi and Gong, Zixuan and Shi, Yiwei and Liu, Yepeng and Miao, Duoqian and Liu, Yang and Liu, Ke and Yi, Kun and Fan, Wei and others},
  journal={arXiv preprint arXiv:2406.01460},
  year={2024}
}

@inproceedings{gao2026mixture,
  title={Mixture of Specialized Vision Experts: Unlocking Complementary Visual Insights for Faithful MLLM Reasoning},
  author={Gao, Yifei and You, Liangliang and Xie, Jiye and Wang, Changwei and Fu, Kexue and Liu, Jingyi and Xu, Rongtao and Kou, Zhiqiang and Xu, Haoran and Gao, Longxiang and others},
  booktitle={European Conference on Computer Vision},
  pages={22--39},
  year={2026},
  organization={Springer}
}

@article{wan2026srpo,
  title={Srpo: Enhancing multimodal llm reasoning via reflection-aware reinforcement learning},
  author={Wan, Zhongwei and Dou, Zhihao and Liu, Che and Zhang, Yu and Cui, Dongfei and Zhao, Qinjian and Shen, Hui and Xiong, Jing and Xin, Yi and Jiang, Yifan and others},
  journal={Advances in Neural Information Processing Systems},
  volume={38},
  pages={153676--153713},
  year={2026}
}

@article{wan2026dsdr,
  title={Dsdr: Dual-scale diversity regularization for exploration in llm reasoning},
  author={Wan, Zhongwei and Shen, Yun and Dou, Zhihao and Zhou, Donghao and Zhang, Yu and Wang, Xin and Shen, Hui and Xiong, Jing and Tao, Chaofan and Zhong, Zixuan and others},
  journal={arXiv preprint arXiv:2602.19895},
  year={2026}
}

@article{liu2026figures,
  title={Figures as programs: Recursive generation of editable scientific figures},
  author={Liu, Yepeng and Dai, Dasen and Liu, Chengzhi and Song, Yiren and Ci, Hai and Zhang, Yu and Zhang, Qi and Shou, Mike Zheng and Wang, Xin Eric and Bu, Yuheng},
  journal={arXiv preprint arXiv:2609.01006},
  year={2026}
}
}

\end{document}